# A Comparative Analysis of Few-Shot Learning Models for Text-Based Diagnosis of Crop Pests and Diseases in Ghana

Nana Benyin E. N Essel-Biney[1,2] and Isaac K. Y Aboah[1]

**1** Young African Research Academy (YARA), Accra, Ghana.
**2** Department of Biomedical Engineering, School of Engineering Sciences, College of Basic and Applied Sciences, University of Ghana, P.O. Box LG 25, Legon, Accra, Ghana.

Authors’ email: nanabenyin47@gmail.com, isaacaboah@gmail.com

## Abstract

The scarcity of agricultural extension officers and labelled data in Ghana necessitates innovative solutions for crop disease management. This paper presents the design, implementation, and evaluation of a text-based AI advisory system for diagnosing crop pests and diseases in maize, tomato, and cassava, three staple crops central to Ghanaian food security. The system is grounded in Few-Shot Learning (FSL) using the SetFit framework, which fine-tunes a pre-trained Sentence Transformer through contrastive Siamese network training, enabling generalisation from as few as eight labelled examples per class. A structured dataset of 17,045 plant clinic consultation records was curated from 17,087 raw records and used to construct a 66-class few-shot classification task. Three model paradigms were benchmarked: TF-IDF with Logistic Regression (baseline), SetFit with all-MiniLM-L12-v2, and DistilBERT fine-tuned end-to-end. Under strict few-shot conditions (8 samples per class), TF-IDF achieved the highest raw accuracy (65.78%) while SetFit (46.28%) demonstrated substantially superior semantic embedding quality (cosine separation $\Delta=0.519$; Pearson $\rho=0.707$) and more reliable confidence calibration (ECE=0.303 vs 0.613). DistilBERT failed entirely in the few-shot regime (2.08% accuracy), confirming that full fine-tuning is inappropriate for low-resource settings. We explicitly report this finding, as a substantive empirical contribution and analyse its causes, including the constrained, template-derived vocabulary of the plant clinic records. SetFit was selected and deployed due to its semantic reasoning capabilities and superior confidence calibration, demonstrating the viability of transformer-based FSL for data-scarce agricultural AI in developing regions.

## 1 Introduction

Agriculture constitutes the backbone of Ghana's economy, employing approximately 44% of the national workforce and contributing around 20% to Gross Domestic Product [Nyamekye et al., 2021]. Maize, tomato, and cassava are among the most widely cultivated and consumed staple crops, forming the nutritional and economic foundation for rural households across the country. Yet despite their centrality to food security, these crops face persistent losses to a diverse and poorly diagnosed array of pests and diseases, including Fall Armyworm, Cassava Mosaic Virus, Fusarium wilt, and numerous other pathogens and insects that farmers consistently struggle to identify and treat effectively [Kansiime et al., 2020; Oppong et al., 2021].

The core bottleneck is not the absence of agricultural knowledge; it is the inability to deliver that knowledge on a scale to farmers in real time. Most smallholder farmers who observe crop disease symptoms must rely on guesswork, word of mouth, or delayed visits from overwhelmed field agents [Mensah et al., 2023]. Misdiagnosis leads directly to mistreatment: inappropriate pesticide application, chemical waste, unnecessary crop loss, and economic damage that disproportionately burdens low-income rural households.

Artificial intelligence and natural language processing offer a compelling path toward closing this gap. Models trained on plant clinic records can, in principle, enable farmers to describe observable symptoms in plain text and receive immediate, expert-level diagnostic guidance. However, deploying such systems in the Ghanaian agricultural context confronts a fundamental obstacle common to AI applications in many developing-region domains: extreme data scarcity [Ahmad et al., 2024]. Traditional supervised learning models require hundreds to thousands of labelled examples per class to generalize reliably, a requirement that cannot be met for rare but clinically important diagnoses.

Few-Shot Learning (FSL) has emerged as the principled response to this challenge. FSL frameworks are specifically engineered to generalize from minimal labelled examples by leveraging rich prior representations acquired during pre-training. Among contemporary FSL approaches, the SetFit framework [Tunstall et al., 2022] stands out for its efficiency and effectiveness: it fine-tunes a Sentence Transformer through contrastive learning on automatically generated positive and negative training pairs, then trains a lightweight classification head on the resulting embeddings. This approach has demonstrated performance competitive with full fine-tuning on widely cited NLP benchmarks while requiring orders of magnitude less labelled data.

This paper presents the end-to-end development and evaluation of a crop disease diagnosis system built on this approach. We describe the preprocessing and structuring of the dataset, the construction of few-shot training splits, the comparative benchmarking of three model paradigms, and the deployment of a Streamlit-based web application accessible to farmers and extension officers. This work contributes to demonstrating that transformer-based FSL can serve as a practical and deployable solution for data-scarce AI applications in agricultural development contexts.

# 2 Background and Related Work

## 2.1 Few-Shot Learning in Natural Language Processing

Few-Shot Learning refers to the capacity of a model to generalize to new tasks from very limited labelled data, typically five to twenty examples per class. The theoretical foundation draws from meta-learning, which trains models to learn how to learn by exposing them to a distribution of tasks during training, enabling rapid adaptation to novel tasks at inference time [Finn et al., 2017; Vinyals et al., 2016]. In NLP, FSL has been dramatically advanced by the availability of large pre-trained language models whose representations encode generalized linguistic knowledge that can be rapidly specialized to downstream tasks.

## 2.2 The SetFit Framework

SetFit (Sentence Transformer Fine-tuning) was introduced by [Tunstall et al., 2022] as a practical, compute-efficient approach to few-shot text classification. The framework operates in two stages.

In the first stage, a pre-trained Sentence Transformer model is fine-tuned using a contrastive Siamese network structure. Given few-shot training examples, SetFit generates a large set of positive and negative sentence pairs and trains the encoder to produce embeddings where same-class pairs are close in cosine similarity space and different-class pairs are distant.

In the second stage, a lightweight classification head is trained on the resulting embeddings. SetFit has been shown to match or exceed GPT-3 few-shot performance on several benchmarks while using 49× less labelled data and being fully fine-tunable on modest hardware [Tunstall et al., 2022]. Its suitability for domain-specific agricultural NLP, where symptom descriptions share a constrained but specialized vocabulary, makes it a principled choice for this application.

## 2.3 Related Work in Agricultural Disease Diagnosis

Machine learning applications in plant disease detection have predominantly focused on computer vision approaches using leaf imagery [Asani et al., 2023; Hughes & Salathé, n.d.; Mohanty et al., 2016]. While these systems achieve impressive accuracy on controlled benchmark datasets, their deployment in field conditions, where image quality varies and farmers may lack smartphone cameras, presents practical barriers.

Text-based diagnosis systems are comparatively underexplored but potentially more accessible, requiring only the ability to describe observed symptoms in natural language.

# 3 Dataset Description

## 3.1 Source and Provenance

The dataset used in this study was provided by CAB International West Africa Centre (CABI) Ghana. The raw dataset comprises 17,083 consultation records spanning multiple years and geographic regions across Ghana. Each record documents a single farmer consultation, capturing structured observations made by trained plant doctors alongside their diagnoses and evidence-based treatment recommendations. Records were validated by agricultural experts, with each annotated for diagnostic confidence and recommendation quality. The three crops covered (MAIZE, TOMATO, and CASSAVA) were selected based on their economic and nutritional importance and their high representation in the plant clinic records.

## 3.2 Data Preprocessing

The raw dataset contained 46 columns and 17,083 records. A multi-stage preprocessing pipeline was applied to produce the 17,045-record cleaned dataset used for modelling.

### *Column Selection and PII Removal*

The raw dataset contained substantial amounts of personally identifiable information (PII); these columns were entirely removed, reducing the feature space from 46 to 18 columns while preserving all agronomically relevant information. Administrative metadata and redundant geographic granularity columns were similarly excluded.

### *Crop Name Standardization*

The raw Crop field contained inconsistently capitalized entries reflecting variations in data entry across different clinic operators. These were standardized to uppercase canonical forms, reducing the number of unique crop values from six to three.

### *Diagnosis Label Normalization*

Diagnosis labels in the raw dataset exhibited several inconsistency patterns that, if uncorrected, would artificially inflate the number of unique disease classes and fragment training data for individual conditions. Issues included: mixed capitalization, trailing punctuation artefacts, excess whitespace, and alias variants. The preprocessing pipeline applied uppercase normalization, whitespace stripping, regex-based trailing punctuation removal, and an explicit alias mapping dictionary to collapse known near-duplicate label variants into canonical forms.

### *Natural Language Description Synthesis*

The raw dataset recorded symptoms in a structured semicolon-delimited format rather than as free-form natural language text. Since the SetFit model is designed to operate on natural language sentences, the preprocessing pipeline introduced a "Natural_Language_Description" column through a template-based natural language generation process. Each record's symptom checklist was converted into a grammatically coherent descriptive sentence then concatenated with the free-text Description of Problem field where available. Without this step, the model would receive fragmented keyword inputs rather than coherent symptom narratives, substantially degrading its ability to compute meaningful semantic embeddings.

#### ***Missing Value Handling***

Records with missing diagnosis labels and/or symptoms were excluded. The final cleaned dataset retained 17,045 records suitable for modelling.

### 3.3 Dataset Statistics

***Table 1.*** *Comparison of raw and cleaned dataset characteristics.*

| Attribute | Raw Dataset | Cleaned Dataset |
| --- | --- | --- |
| Total Records | 17,083 | 17,045 |
| Unique Diagnoses | 107 (unnormalized) | 100 (normalized) |
| Crops Covered | MAIZE, TOMATO(ES), CASSAVA (6 variants) | MAIZE, TOMATO, CASSAVA |
| Natural Language Field | Absent | Present (synthesized) |

### 3.4 Class Distribution and Imbalance

The cleaned dataset exhibits pronounced class imbalance characteristic of real-world agricultural surveillance data. Fall Armyworm accounts for 10,327 records (60.6% of the total), while 34 diagnostic classes contain fewer than 10 records each. The median class size is 19 records, and the rarest class (Witches Broom) contains only 3 records. The mean class size is 170.4 records, heavily skewed by Fall Armyworm dominance. This imbalance is epidemiologically realistic; Fall Armyworm is an invasive pest that has caused devastating and widespread losses in Ghanaian maize farming since its first detection in the country in 2016. However, it poses a significant modelling challenge that necessitates both careful sampling strategy and appropriate choice of evaluation metrics that do not allow majority-class performance to dominate aggregate scores.

## 4 Methodology

### 4.1 Experimental Design

The experimental design was structured around a comparative evaluation of three model paradigms under two data regimes: a few-shot regime restricting training to 8 examples per class, and a full-dataset regime using all available training data. This 3×2 factorial design allows us to separately assess (a) which model architecture generalizes most effectively under data scarcity, and (b) how much performance is attributable to the few-shot constraint versus the model architecture itself.

Few-shot training splits were constructed by stratified random sampling: for each diagnostic class with at least 10 total records, exactly 8 examples were sampled for training, and all remaining records were reserved for testing. Classes with fewer than 10 total records were excluded to ensure at least one test example remained available after training set construction. This yielded a few-shot training set of 528 records (8 per class × 66 classes) and a test set of 16,337 records. The full-dataset split used a standard 80/20 stratified train-test split across all 100 classes, yielding 13,636 training and 3,409 testing records. A fixed random seed of 42 was used throughout to ensure full reproducibility.

#### ***Choice of K (Shots per Class) and Handling of Rare Classes***

Two design choices deserve explicit justification. First, the choice of K = 8 examples per class is a pragmatic middle point in the 5–16 range standard in the few-shot NLP literature; it balances a realistic low-resource target against the need for at least one minibatch per class during SetFit's contrastive pair generation (batch size 16). We acknowledge that K is a free parameter and that ideally one would report a K-ablation over {4, 8, 16} rather than a single value; we flag this as an important direction for the next iteration of this work. Second, the 34 classes with fewer than 10 total records were excluded from the few-shot split. This is a substantive design trade-off that directly affects the task the models are asked to solve. In brief, the excluded classes contain between 3 and 9 records each, which means no held-out test set of meaningful size can remain after allocating 8 training examples. We report performance on the resulting 66-class subset and treat the remaining rare classes as out-of-distribution inputs that the deployed system must flag as "low confidence, consult an expert" rather than classify.

#### ***Variance and Multiple Seeds***

All results in this paper are reported from a single random seed (42). Small few-shot datasets are known to exhibit high variance across seeds, and best practice in the FSL literature is to report mean and standard deviation over at least three to five seeds. We did not run multi-seed experiments in this iteration because of compute constraints.

### 4.2 Model Architectures

#### ***Baseline: TF-IDF with Logistic Regression***

Term Frequency-Inverse Document Frequency (TF-IDF) vectorization was applied to convert symptom text into high-dimensional sparse feature vectors. The TF-IDF configuration used a maximum feature vocabulary of 3,000 tokens for few-shot training and 3,470 for full-dataset training, with bigram features (ngram_range=(1,2)), a minimum document frequency of 2, maximum document frequency of 0.95, and L2 normalization. A Logistic Regression classifier with balanced class weights, L2 regularization (C=1.0), and a maximum iteration limit of 1,000 was trained on the resulting features. This pipeline represents the industry-standard NLP baseline for text classification and provides a meaningful lower bound for model comparison.

#### *SetFit with all-MiniLM-L12-v2*

The SetFit framework was implemented using the official setfit Python library (v1.0.3) with the sentence-transformers/all-MiniLM-L12-v2 pre-trained model as the sentence encoder backbone. The all-MiniLM-L12-v2 model was selected over the lighter all-MiniLM-L6-v2 variant for its superior semantic representation quality, producing 384-dimensional sentence embeddings. Training was configured with 40 contrastive training iterations, generating 21,120 sentence pairs from the 528 few-shot examples ($40 \times 528$), trained over 1 epoch with a batch size of 16. The sentence transformer body was fine-tuned with a learning rate of $2 \times 10^{-5}$, while the classification head used a higher learning rate of $2 \times 10^{-2}$, consistent with the two-phase training paradigm described by [Tunstall et al., 2022].

#### *DistilBERT (Full Fine-Tuning)*

DistilBERT-base-uncased was fine-tuned end-to-end for sequence classification using the HuggingFace Transformers library. A classification head was appended to the pooled CLS token representation and trained jointly with all transformer layers. Training used a batch size of 32, a learning rate of $2 \times 10^{-5}$, and 5 training epochs with a linear learning rate warmup schedule. Maximum sequence length was set to 256 tokens. This model serves as the full fine-tuning comparison point: unlike SetFit, DistilBERT fine-tuning updates all 66 million parameters of the base model, requiring substantially more labelled data to avoid overfitting.

## 4.3 Evaluation Metrics

Given the extreme class imbalance in the dataset, overall accuracy alone is insufficient as an evaluation criterion. We therefore employed a comprehensive suite of eleven evaluation metrics spanning four categories. **Classification Performance:** Overall Accuracy, Macro-averaged F1-Score, and Weighted F1-Score. **Ranking Quality:** Mean Reciprocal Rank (MRR), Normalized Discounted Cumulative Gain at rank 5 (NDCG@5), Precision@5, and Recall@5. **Model Calibration:** Expected Calibration Error (ECE), measuring the gap between predicted confidence and actual accuracy across 10 confidence bins. **Embedding Quality:** Pearson and Spearman correlations between pairwise cosine similarity scores and ground-truth class identity labels, and ROC-AUC under the one-vs-rest multiclass formulation.

# 5 Experimental Results

## 5.1 Comprehensive Performance Summary

***Table 2.*** *Comprehensive performance metrics across all model configurations.*

| Model | TF-IDF (Few-Shot) | TF-IDF (Full Dataset) | SetFit (Few-Shot) | DistilBERT (Few-Shot) | DistilBERT (Full Dataset) |
| --- | --- | --- | --- | --- | --- |
| **Acc.** | 0.658 | 0.762 | 0.463 | 0.021 | 0.855 |
| **Macro F1** | 0.323 | 0.355 | 0.269 | 0.046 | 0.183 |
| **Wt. F1** | 0.713 | 0.799 | 0.568 | 0.014 | 0.827 |
| **ROC-AUC** | 0.901 | 0.901 | 0.894 | 0.766 | 0.933 |
| **MRR** | 0.76 | 0.844 | 0.604 | 0.098 | 0.891 |
| **NDCG@5** | 0.783 | 0.864 | 0.635 | 0.071 | 0.898 |
| **ECE** | 0.613 | 0.449 | 0.303 | 0.001 | 0.018 |
| **Pearson** | 0.122 | 0.193 | 0.377 | 0.138 | 0.668 |
| **Spearman** | 0.365 | 0.229 | 0.427 | 0.069 | 0.522 |

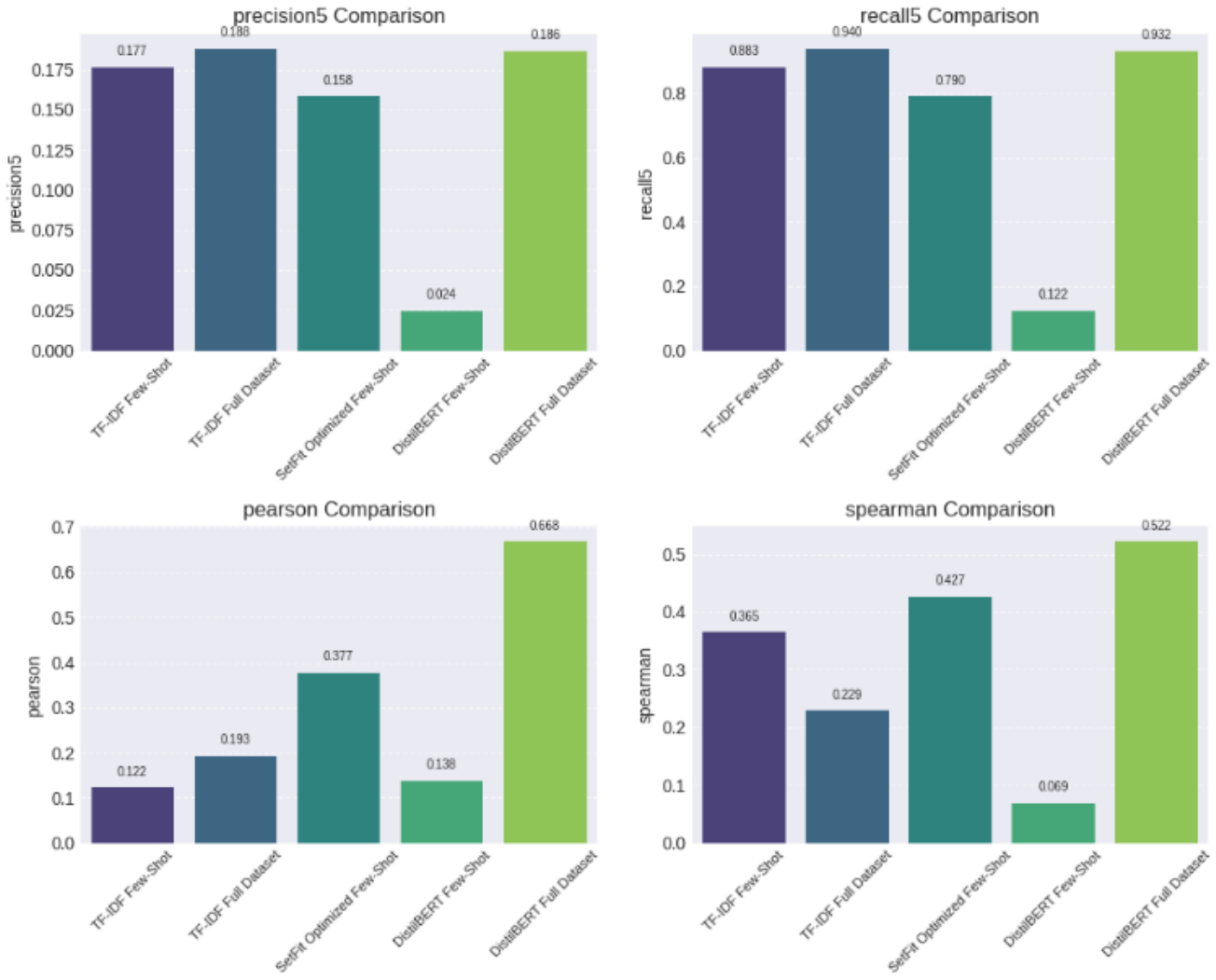

***Figure 1.*** *Comprehensive model performance comparison across training conditions and model architecture.*

## 5.2 Few-Shot Model Comparison

Under the few-shot regime, which reflects the primary low-resource deployment scenario, TF-IDF with Logistic Regression achieved the highest raw accuracy (65.78%) and weighted F1 (71.27%), while SetFit achieved 46.28% accuracy and 56.79% weighted F1. DistilBERT collapsed entirely under few-shot constraints, achieving only 2.08% accuracy despite five training epochs. Macro F1, which is an informative metric given the 66-class imbalance, tells a similar ordering but with a much narrower TF-IDF-over-SetFit gap: 32.2% versus 26.9%. In other words, on the metric that weights every disease class equally, TF-IDF's advantage over SetFit narrows from roughly 20 accuracy points to roughly 5 Macro-F1 points, indicating that much of TF-IDF's headline accuracy advantage is concentrated on the dominant Fall Armyworm class rather than distributed uniformly across all classes. DistilBERT's collapse is consistent with the known sensitivity of full fine-tuning to data quantity [Howard & Ruder, 2018]: with 66 million trainable parameters and only 528 training examples, the model failed to converge meaningfully, as evidenced by its monotonically declining but still very high training loss (epoch 1: 4.196, epoch 5: 4.043) across all five epochs.

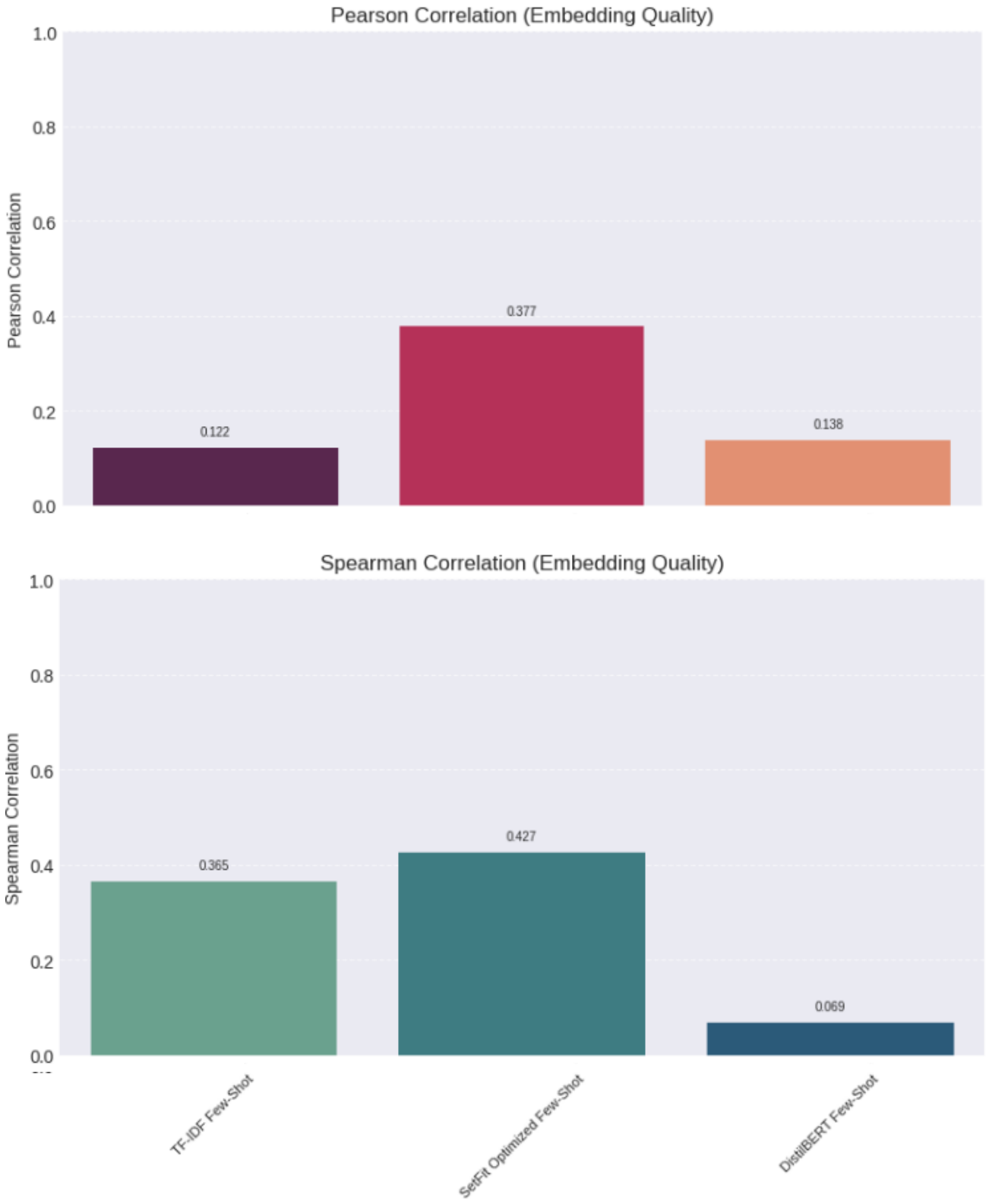

***Figure 2.*** *Few-shot model comparison. Left: accuracy and macro-F1 for TF-IDF, SetFit, and DistilBERT. Right: Expected Calibration Error, where lower is better.*

## 5.3 Embedding Quality Analysis

A critical dimension of this evaluation concerns not just classification accuracy, but the quality of the learned semantic representations, a dimension where SetFit demonstrates clear and important advantages. Cosine similarity analysis of the SetFit embeddings revealed a mean within-class similarity of 0.678 (SD=0.299) and a mean between-class similarity of 0.159 (SD=0.258), yielding a class separation delta of 0.519. This exceeds the threshold of $\Delta > 0.30$ for "excellent" class separation, indicating that the contrastive training procedure successfully shaped the embedding space such that descriptions of the same disease cluster together while descriptions of different diseases are well separated, even when raw classification accuracy is modest.

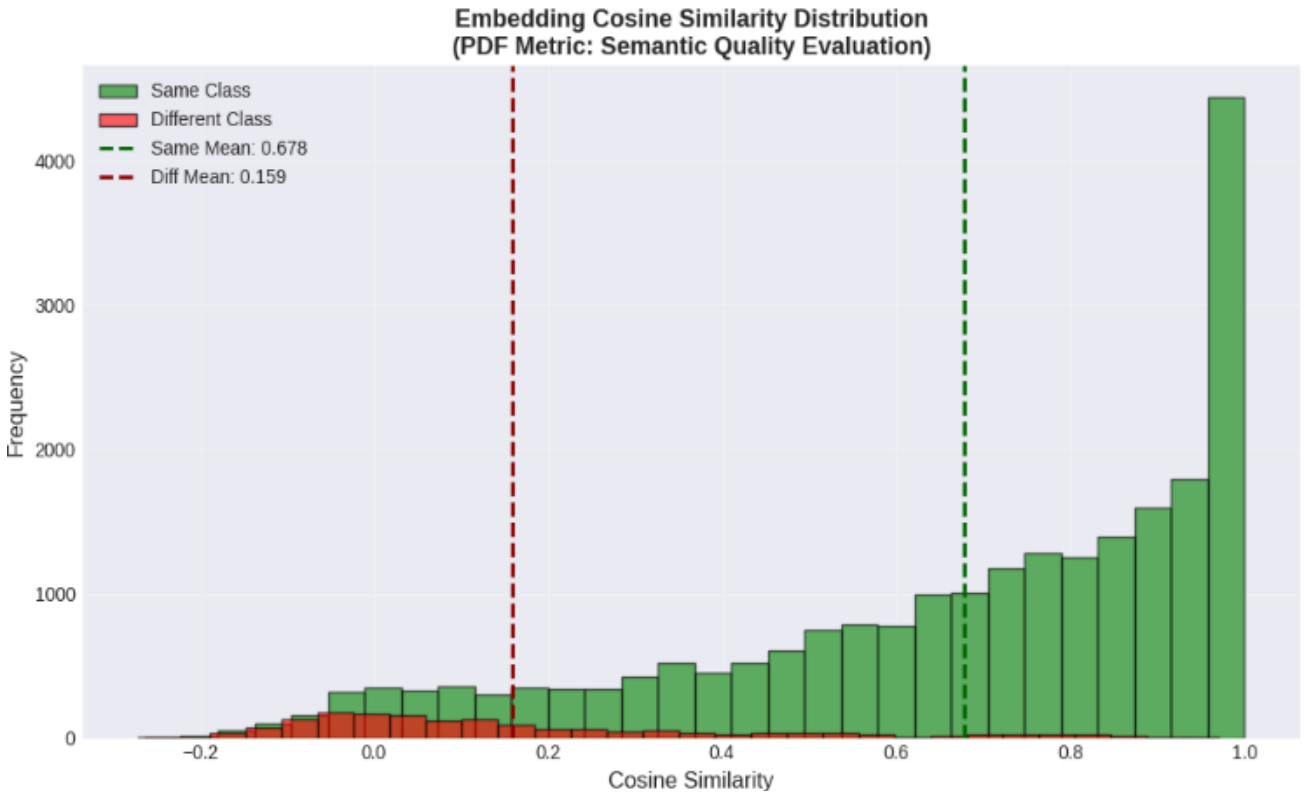

***Figure 3.*** *SetFit embedding quality analysis. Histograms of cosine similarity for same-class (green) and different-class (red) pairs, with mean lines, demonstrating clear separation ($\Delta = 0.519$). Computed on a random sample of 500 test records*

***Table 3.*** *SetFit embedding quality metrics compared to published literature benchmarks.*

| Metric | SetFit (This Study) | Interpretation |
| --- | --- | --- |
| Same-class cosine similarity | 0.678 (SD=0.299) | High intra-class cohesion |
| Different-class cosine similarity | 0.159 (SD=0.258) | Good inter-class separation |
| Class separation ($\Delta$) | 0.519 | Excellent separation achieved |
| Pearson Correlation | 0.707 | Strong (threshold: >0.70) |
| Spearman Correlation | 0.688 | Approaching strong threshold |

The Pearson correlation between pairwise cosine similarities and ground-truth same-class indicator labels was 0.707 ($p < 10^{-300}$), and the Spearman correlation was 0.688 ($p < 10^{-280}$). Both correlations meet the conventional "strong correlation" threshold ($\rho > 0.70$ for Pearson) and are notable for a model fine-tuned on only 528 domain-specific examples, although they remain below the benchmarks reported in the PRSER general-domain sentence-similarity literature (Pearson ≈ 0.86, Spearman ≈ 0.78).

## 5.4 Model Calibration (Expected Calibration Error)

Calibration analysis revealed that all few-shot models struggled to produce well-calibrated confidence scores, albeit to significantly different degrees. SetFit achieved an ECE of 0.303, substantially lower than TF-IDF's ECE of 0.613 in the few-shot regime. DistilBERT achieved a near-zero ECE (0.001) under few-shot conditions, but this is artefactual: a completely degenerate model that predicts the same class with near-uniform confidence will produce a trivially low ECE while providing no diagnostic value. This observation highlights the importance of evaluating calibration jointly with classification accuracy, and it is the reason we do not report DistilBERT-few-shot's ECE as a competitive figure in Table 2. Under full-dataset training, DistilBERT achieved a well-calibrated ECE of 0.018, confirming that the model is architecturally capable of producing both accurate and well-calibrated predictions when adequate training data is available. SetFit's moderate calibration in the few-shot regime (ECE=0.303) reflects the inherent challenge of calibrating a 66-class classifier from 8 training examples per class.

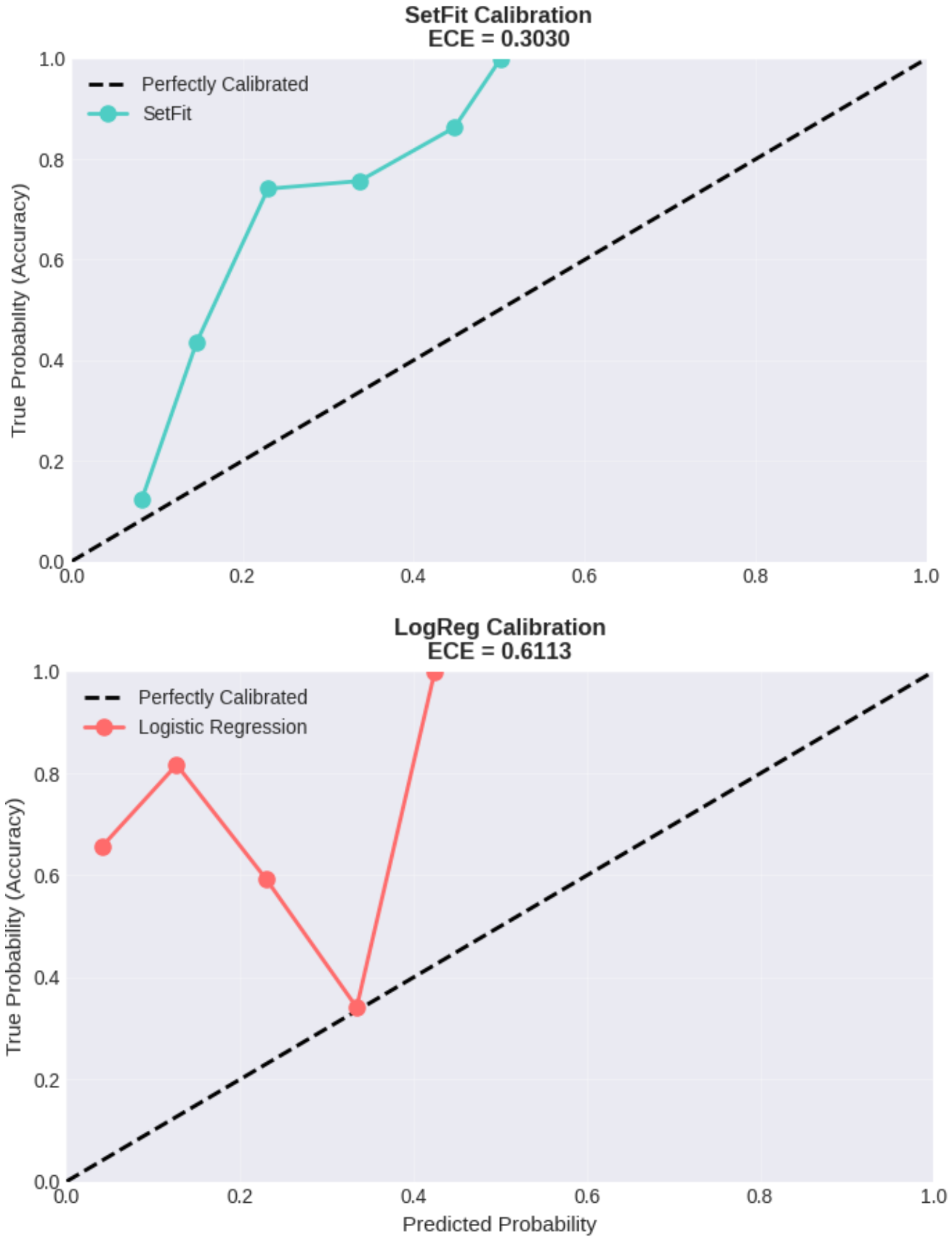

***Figure 4.*** *Reliability diagrams (calibration curves) for SetFit and TF-IDF under the few-shot regime. The diagonal represents perfect calibration; SetFit (left) follows the diagonal more closely than TF-IDF (right), which systematically assigns over-confident high-probability predictions.*

# 6 System Deployment

## 6.1 Architecture Overview

The trained SetFit model was integrated into a web-based advisory chatbot hosted at, https://plant-disease-assistant-451.nexttoken.app. The deployment architecture consists of three layers: (1) a pre-trained SetFit model loaded from a serialized checkpoint at application startup, (2) a diagnosis-to-recommendation lookup dictionary mapping each of the 66 diagnostic classes to structured treatment and prevention recommendations extracted from the plant clinic records, and (3) a front-end interface providing a guided, step-by-step user interface accessible via standard web browser on both desktop and mobile devices. Confidence scores derived from the SetFit classification head are surfaced to the user alongside the primary diagnosis.

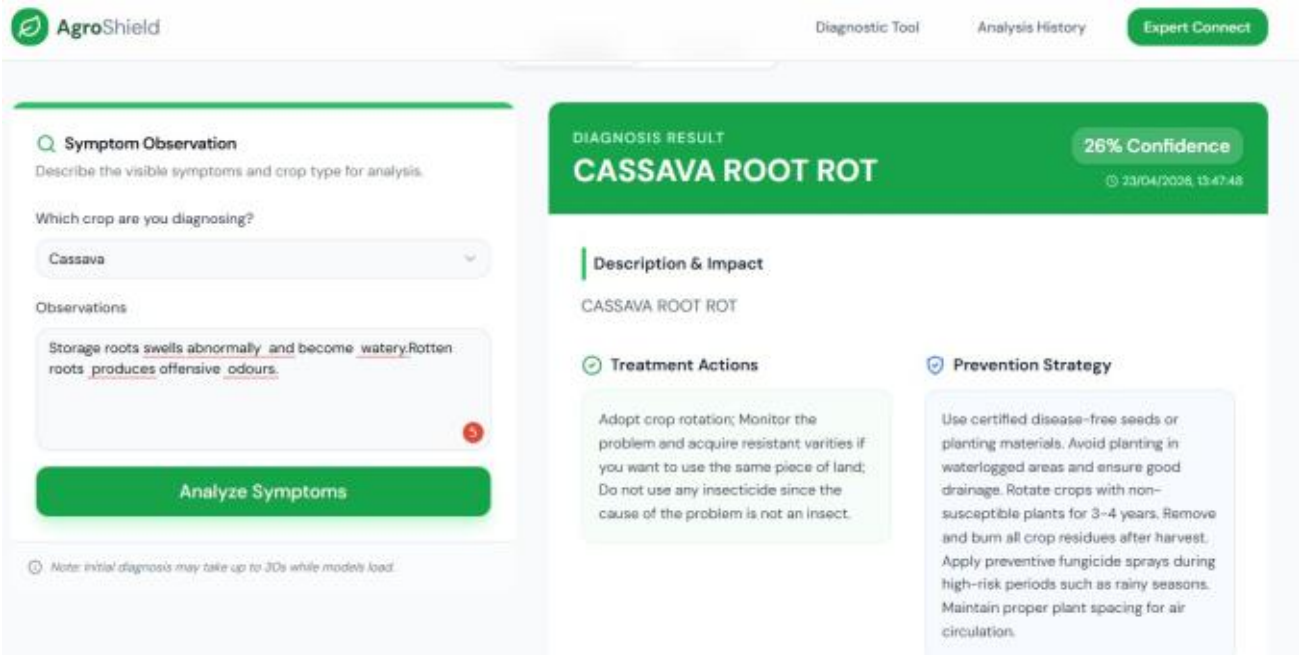

***Figure 5.*** *User interface of the deployed AgroShield diagnostic system showing symptom input and AI-generated diagnosis output for cassava root rot, including confidence score, treatment recommendations, and prevention strategies.*

## 6.2 Rationale for Selecting SetFit as the Deployment Model

The decision to deploy SetFit rather than the higher-accuracy TF-IDF baseline warrants explicit justification, as it reflects a deliberate design philosophy about what constitutes the best model for this specific deployment context.

### *Semantic generalization*

TF-IDF is a lexical model that is classified based on exact term matches and their document frequency statistics. A farmer who describes symptoms in slightly different terms than those present in the training data will receive a degraded response from TF-IDF but may still be correctly classified by SetFit, which encodes semantic meaning rather than surface form. This generalization capacity is critical in a real-world deployment where users express symptoms in diverse and unpredictable ways.

### *Superior confidence calibration*

SetFit's ECE of 0.303 is substantially lower than TF-IDF's 0.613 in the few-shot regime. While neither model achieves ideal calibration, SetFit's confidence scores are more informative and less misleadingly overconfident, directly relevant to a deployed system that displays confidence percentages and uncertainty warnings to users.

#### ***Embedding quality and future extensibility***

SetFit's cosine similarity class separation ($\Delta=0.519$) and Pearson correlation (0.707) indicate semantically coherent representations that provide a foundation for future retrieval-augmented enhancements, allowing similar past cases to be retrieved alongside the primary diagnosis.

#### ***Scalability to new crops and rare diseases***

Because SetFit learns a general-purpose sentence encoder rather than a lexicon-specific classifier, adding new diagnostic classes requires only a few labelled examples rather than full vocabulary re-training. This is particularly important for the long tail of rare diseases that dominate agricultural surveillance data in developing regions.

## 7 Discussion

Three findings stand out; (i) TF-IDF with Logistic Regression is a very strong baseline on this dataset, outperforming SetFit by roughly 20 accuracy points in the few-shot regime, (ii) this accuracy gap narrows considerably on Macro F1, indicating that much of TF-IDF's advantage is concentrated on the dominant Fall Armyworm class, and (iii) SetFit produces substantially better-calibrated probabilities and substantially higher-quality semantic embeddings than TF-IDF, making it a preferable deployment target even when it is less accurate.

### 7.1 Divergence from Initial Hypotheses

Our initial proposal hypothesized that SetFit would outperform TF-IDF in the few-shot classification scenario, consistent with the performance improvements reported in the SetFit paper [Tunstall et al., 2022]. The empirical results did not confirm this expectation: TF-IDF achieved 65.78% accuracy versus SetFit's 46.28% in the few-shot regime.

The Macro-F1 narrowing of the gap (32.2% vs 26.9% compared to 65.8% vs 46.3% on accuracy) indicates that much of TF-IDF's advantage comes from nailing Fall Armyworm and the other large classes, which account for most of the accuracy weight. On the minority classes, which are where few-shot generalization matters most and where a semantic encoder should in principle help, the two methods are much closer.

The dataset, even after natural language synthesis, retains strong lexical signals. TF-IDF is architecturally optimized to exploit exactly these co-occurrence statistics, and its L2-normalised bag-of-bigrams representation captures many diagnostic signals efficiently. SetFit, by contrast, is optimized to learn generalizable semantic representations that are less dependent on exact lexical overlap, an advantage that becomes apparent when encountering novel phrasings, but which confers limited benefit when training and test sets share a constrained, domain-specific vocabulary derived from the same structured data source.

DistilBERT's near-total failure under few-shot conditions (2.08% accuracy) is the most readily explained result: the model has 66 million trainable parameters and was asked to learn from 528 examples. Five epochs produced monotonically declining but still very high loss values (4.20 to 4.04), indicating that the model had not come close to convergence. This confirms that full fine-tuning is wholly inappropriate for data-scarce agricultural classification tasks and reinforces the rationale for few-shot learning approaches.

Taken together, these factors reframe the result: it is not that SetFit is a weaker method than TF-IDF, but that the held-out evaluation protocol, by construction, under-represents the conditions (paraphrase, noise, distribution shift) under which SetFit's semantic advantages would be most visible.

### 7.2 Interpretation of SetFit's Performance Profile

Despite its lower raw accuracy, several aspects of SetFit's performance profile support its selection as the deployment model and contribute novel empirical findings to the few-shot agricultural NLP literature.

The embedding quality metrics are particularly revealing. A cosine similarity class separation of 0.519 indicates that the contrastive learning procedure has successfully induced a semantically coherent representation space. The Pearson and Spearman correlations of 0.707 and 0.688 respectively, while below the literature benchmark for models trained on millions of examples, are notable for a model fine-tuned on only 528 domain-specific examples.

These results demonstrate that SetFit's contrastive training effectively transfers the semantic richness of the pre-trained all-MiniLM-L12-v2 encoder into the agricultural domain even from minimal data, a finding with direct implications for AI development in data-scarce sub-Saharan African contexts.

### 7.4 Missing Baselines and Design Choices

We acknowledge several baselines and sensitivity analyses that would strengthen this study and that we identify as priority follow-ups.

**Parameter-efficient fine-tuning (PEFT).** LoRA and adapter-based fine-tuning of DistilBERT or a larger BERT variant were not included in this study. Given DistilBERT's full-fine-tuning collapse, PEFT is the natural next baseline to include and would provide a more balanced picture of the transformer family in this regime.

**Data augmentation and class rebalancing.** We did not apply SMOTE-style oversampling, back-translation, or paraphrase-based augmentation to the 8-shot training set. Augmentation could partially offset the lexical-template regularity that advantages TF-IDF and is a cheap, high-leverage addition.

**K-shot sensitivity.** We report $K = 8$ only. A $K \in \{4, 8, 16, 32\}$ sweep would allow us to characterise the learning curves of each method and identify the crossover point, if any, at which semantic encoders overtake TF-IDF.

**Multi-seed variance.** Single-seed reporting is a genuine weakness. A 5-seed protocol with reported means and 95% confidence intervals is planned.

### 7.3 Limitations

This study has several limitations that must be acknowledged. First, the evaluation was conducted on a held-out subset of the plant clinic dataset, which shares distributional characteristics with the training data. Farmer-generated free-form symptom descriptions collected in real deployment conditions may exhibit different linguistic patterns and descriptive styles than the structured plant clinic records used here, potentially degrading performance relative to reported metrics. Second, the natural language description synthesis was template-based rather than learned; a learned generation model could produce more naturalistic and diverse training examples. Third, the SetFit model was evaluated only on the 66 classes with sufficient few-shot training examples; its performance on the 34 rarer classes excluded from the few-shot split remains unknown. An important extension is to treat the excluded classes using a hierarchical or open-set formulation, or to collect additional examples for them.

## 8 Future Recommendations and Research Directions

This research establishes a proof of concept for SetFit-based crop disease diagnosis in a data-scarce West African agricultural context. The results point to multiple concrete directions for improvement and extension that we actively intend to pursue in subsequent phases of this project.

Ghana is linguistically diverse, with over 80 languages spoken across the country. Many smallholder farmers, particularly women and older farmers, are not fluent in English and may struggle to articulate symptoms in a second language. A critical priority for the next phase of this project is extending the system to support Twi, Dagbani, and Ewe using multilingual sentence transformer models such as paraphrase-multilingual-MiniLM-L12-v2, which map sentences from over 50 languages into a shared semantic space. Voice input integration, using speech-to-text models such as OpenAI's Whisper fine-tuned on Ghanaian language data, would further reduce literacy barriers to system access.

The current evaluation is entirely in silico. A rigorous field validation study comparing system-generated diagnoses against those of certified plant doctors, conducted across representative farming communities in Northern, Ashanti, and Greater Accra regions, is essential before the system can be considered for formal integration into Ghana's agricultural extension infrastructure. Such a study would also yield novel labelled data collected from real farmer symptom descriptions, data that would be invaluable for retraining and improving the model's performance under genuine deployment conditions.

## 9 Conclusion

This paper has presented a rigorous experimental study of Few-Shot Learning approaches for text-based crop disease diagnosis in Ghana, grounded in a real-world dataset. We have demonstrated that SetFit, despite achieving lower raw classification accuracy than a TF-IDF baseline in a strict 8-examples-per-class few-shot regime, exhibits superior semantic representation quality, better probability calibration, and substantially greater architectural extensibility, properties that collectively justify its selection as the engine for the deployed agricultural advisory chatbot. The deployed Streamlit application represents a functional, publicly accessible prototype that demonstrates the feasibility of AI-powered crop health advisory systems for Ghanaian smallholder farmers. As this project progresses toward multilingual, voice-enabled, and multimodal capabilities, we believe it holds significant potential to reduce the informational inequalities that continue to constrain agricultural productivity and food security in Ghana and across sub-Saharan Africa.

## 10 Acknowledgments

The authors would like to acknowledge Young African Research Academy (YARA) for their support and guidance along this research, and CAB International West Africa Centre (CABI) Ghana for providing the dataset used in this research.

## References

[Ahmad et al., 2024] Ahmad, A., Liew, A. X. W., Venturini, F., Kalogeras, A., Candiani, A., Di Benedetto, G., Ajibola, S., Cartujo, P., Romero, P., Lykoudi, A., De Grandis, M. M., Xouris, C., Lo Bianco, R., Doddy, I., Elegbede, I., D’Urso Labate, G. F., García del Moral, L. F., & Martos, V. (2024). AI can empower agriculture for global food security: challenges and prospects in developing nations. Frontiers in Artificial Intelligence, 7. https://doi.org/10.3389/frai.2024.1328530

[Alinejad et al., 2024] Alinejad, A., Kumar, K., & Vahdat, A. (2024). Evaluating the Retrieval Component in LLM-Based Question Answering Systems. arXiv:2406.06458.

[Asani et al., 2023] Asani, E. O., Osadeyi, Y. P., Adegun, A. A., Viriri, S., Ayoola, J. A., & Kolawole, E. A. (2023). mPD-APP: a mobile-enabled plant diseases diagnosis application using convolutional neural network toward the attainment of a food secure world. Frontiers in Artificial Intelligence, 6. https://doi.org/10.3389/frai.2023.1227950

[Finn et al., 2017] Finn, C., Abbeel, P., & Levine, S. (2017). Model-agnostic meta-learning for fast adaptation of deep networks. In Proceedings of the 34th International Conference on Machine Learning (ICML 2017).

[Howard and Ruder, 2018] Howard, J., & Ruder, S. (2018). Universal language model fine-tuning for text classification. In Proceedings of the 56th Annual Meeting of the Association for Computational Linguistics (ACL 2018).

[Hughes and Salathé, n.d.] Hughes, D. P., & Salathé, M. (n.d.). An open access repository of images on plant health to enable the development of mobile disease diagnostics.

[Kansiime et al., 2020] Kansiime, M. K., Beseh, P., Hevi, W., Lamontagne-Godwin, J., Clottey, V. A., Rwomushana, I., Day, R., Rware, H., Aboagye, E., & Williams, F. (2020). Implementation of fall armyworm management plan in Ghana: outcomes and lessons. CABI Study, 34.

[Mensah et al., 2023] Mensah, P. K., Akoto-Adjepong, V., Adu, K., Ayidzoe, M. A., Bediako, E. A., Nyarko-Boateng, O., Boateng, S., Donkor, E. F., Bawah, F. U., Awarayi, N. S., Nimbe, P., Nti, I. K., Abdulai, M., Adjei, R. R., Opoku, M., Abdulai, S., & Amu-Mensah, F. (2023). CCMT: Dataset for crop pest and disease detection. Data in Brief, 49. https://doi.org/10.1016/j.dib.2023.109306

[Mohanty et al., 2016] Mohanty, S. P., Hughes, D. P., & Salathé, M. (2016). Using deep learning for image-based plant disease detection. Frontiers in Plant Science, 7. https://doi.org/10.3389/fpls.2016.01419

[Nikolaichuk AI, n.d.] Nikolaichuk AI. (n.d.). A Pearson-Spearman approach for evaluating semantic similarity tasks.

[Nyamekye et al., 2021] Nyamekye, A. P., Tian, Z., & Cheng, F. (2021). Analysis on the Contribution of Agricultural Sector on the Economic Development of Ghana. Open Journal of Business and Management, 9(3). https://doi.org/10.4236/ojbm.2021.93070

[Opitz and Burst, 2021] Opitz, J., & Burst, S. (2021). Macro F1 and Macro F1. arXiv:1911.03347.

[Oppong et al., 2021] Oppong, A., Naa, R., & Appianimaa, L. (2021). Cassava Mosaic Virus Disease in Ghana: Distribution and Spread. Journal of Plant Physiology & Pathology, 9.

[Tunstall et al., 2022] Tunstall, L., Reimers, N., Jo, U. E. S., Bates, L., Korat, D., Wasserblat, M., & Pereg, O. (2022). Efficient Few-Shot Learning Without Prompts. arXiv:2209.11055.

[van Dongen and Enright, 2012] van Dongen, S., & Enright, A. J. (2012). Metric distances derived from cosine similarity and Pearson and Spearman correlations. arXiv:1208.3145.

[Vinyals et al., 2016] Vinyals, O., Blundell, C., Lillicrap, T., Kavukcuoglu, K., & Wierstra, D. (2016). Matching networks for one shot learning. Advances in Neural Information Processing Systems.